\documentclass[10pt,twocolumn,letterpaper]{article}

\usepackage[pagenumbers]{cvpr}

\newcommand{\ours}{SealWM}

\usepackage{capt-of} 

\usepackage{graphicx,booktabs,amssymb,placeins}

\definecolor{cvprblue}{rgb}{0.21,0.49,0.74}
\usepackage[pagebackref,breaklinks,colorlinks,allcolors=cvprblue]{hyperref}
\usepackage{xcolor}
\usepackage{ulem}

\def\confName{CVPR}
\def\confYear{2027}

\title{SealWM:
Structured Visual World Model for Reinforcement Learning}
\author{Rui Yang$^{1,*}$ \quad Yiren Lu$^{1,*}$ \quad Yiran Qiao$^{1}$ \quad Yunlai Zhou$^{1}$ \quad Jing Ma$^{1,\dagger}$\\
$^{1}$Case Western Reserve University\\
{\small $^{*}$Equal contribution \qquad $^{\dagger}$Corresponding author}
}

\begin{document}

\twocolumn[{%
\renewcommand\twocolumn[1][]{#1}%
\maketitle
\vspace{-1.5em}
\begin{center}
    \centering
    \captionsetup{type=figure}
    \includegraphics[width=\textwidth]{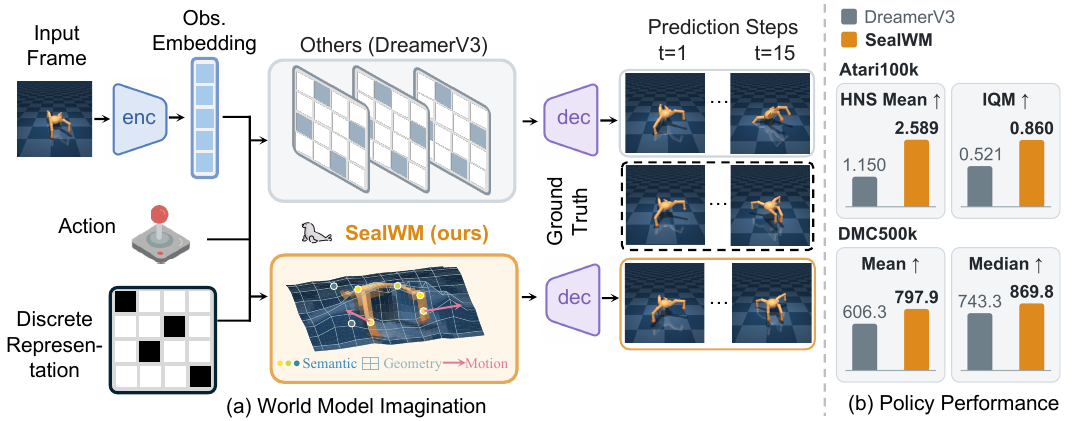}
    \captionof{figure}{
SealWM structures world-model representations to improve both imagination and control.
(a) World model imagination.
Given an observation embedding, an action, and a discrete latent representation, DreamerV3 and SealWM predict future observations through imagined rollouts.
Gray grids illustrate DreamerV3's unstructured hidden representations.
SealWM instead structures its representation into semantic (colored dots), geometric (blue grid), and motion (pink arrows) components.
At step 15, DreamerV3's prediction drifts from the ground truth, whereas SealWM's prediction remains visually closer to it.
(b) Policy performance.
SealWM outperforms DreamerV3 on all four metrics, more than doubling the mean human-normalized score (HNS) on Atari100k (2.589 vs.\ 1.150).
    }
    \label{fig:teaser}
\end{center}%
}]

\begin{abstract}

Many model-based reinforcement learning (MBRL) methods improve sample efficiency by training policies on trajectories imagined by a learned world model rather than relying solely on real environment interactions.
Effective imagination requires capturing how the environment evolves in response to actions. 
Most existing methods rely on RGB reconstruction to learn world-model representations. 
However, accurate visual reconstruction does not guarantee that the model captures the underlying mechanisms governing how the world evolves. 
Inspired by the functional specialization and interaction of human visual pathways, we introduce \textbf{\ours{}}, a structured world model that learns complementary \textbf{Se}mantic and physic\textbf{al} representations. 
\ours{} organizes the deterministic recurrent state of a recurrent state-space model (RSSM) around semantic and physical representations, with the physical representation further divided into geometry and motion components. 
These specialized components capture different aspects of the environment while exchanging information to jointly model its evolution.
In this way, \ours{} integrates semantic context with physical information to model the consequences of actions, providing a structured basis for policy learning through imagination. 
Experiments on Atari100k and the DeepMind Control Suite show consistent gains over DreamerV3, 
improving Atari100k IQM by 65.1\% and DMC mean return by 31.6\%.
These results suggest that learning complementary semantic and physical representations can make world-model imagination more effective for policy learning.

\end{abstract}    

\section{Introduction}

In model-based reinforcement learning (MBRL), world models predict how an environment evolves in response to actions, enabling agents to learn from imagined experience and thereby improve sample efficiency.
The effectiveness of this process depends on how accurately the world model captures the dynamics relevant to decision-making. 
Better world modeling can therefore provide more informative imagined trajectories and support better policy learning. 
Existing world models \cite{hafner2025mastering, robine2023transformerbased, hafner2020mastering, hafner2019learning, hafner2019dream}  
typically rely on image reconstruction to learn their latent representations. 
However, accurate visual reconstruction does not guarantee that the model captures the underlying mechanisms governing how the world evolves.
Other approaches explore alternative representations and learning objectives, including pretrained visual features \cite{zhou2025dinowm}, event prediction \cite{peng2026from}, and prototypical representations \cite{deng2022dreamerpro}. 
While these approaches enrich world-model representations beyond RGB reconstruction, they focus on selected aspects of the environment and lack a comprehensive framework for jointly modeling the factors governing its evolution.

To capture the underlying mechanisms governing how the world evolves, world models should go beyond RGB reconstruction and account for the complementary information needed to predict environmental changes. Semantic information describes what is present, while physical information captures spatial structure and motion. Together, they provide essential cues for anticipating the consequences of different actions.
Human vision~\cite{milner2017two, goodale1992separate, van2015interactions, cloutman2012interaction} offers a useful inspiration through its two specialized yet interacting streams: the ventral stream supports object recognition, while the dorsal stream supports spatial processing and visually guided action. 

Inspired by this organization, we propose \textbf{\ours{}}, a structured world model with \textit{specialized semantic and physical streams} that exchange information to jointly model the environment’s evolution. Specifically, following prior work \cite{hafner2025mastering, peng2026from, deng2022dreamerpro}, we adopt a recurrent state-space model (RSSM) as our backbone and partition its deterministic recurrent state into semantic and physical components, alongside an unconstrained free component.
The free component preserves the flexibility to represent appearance details and other information not explicitly captured by the semantic and physical components.
The physical component is further divided into geometry and motion components.
To encourage each component to learn its intended role, we introduce additional supervision tailored to its function. Specifically, we supervise the semantic component with features extracted by a visual foundation model \cite{oquab2023dinov2}, the geometry component with depth, and the motion component with optical flow or scene flow.

Furthermore, motivated by the contribution of ventral-stream semantic information to visually guided action \cite{milner2017two}, we introduce a structured topology of direct recurrent-memory connections to provide semantic-to-physical guidance.
At each time step, each component updates its representation using selected memories from the previous deterministic state, together with the previous stochastic state and action.
The geometry and motion components read the previous semantic state for contextual guidance, but not vice versa.
They also read each other's previous states, enabling bidirectional interaction, since spatial structure helps interpret movement, while motion provides temporal cues about geometric relationships.
This topology specifies the direct recurrent-memory connections while still allowing indirect coupling through the shared stochastic state.
These memory reads are integrated into a single recurrent update for each component, allowing complementary information to shape how the world model updates its representation of the evolving environment.

We evaluate \ours{} on 10 tasks from the DeepMind Control Suite and all 26 games in Atari100k, covering both continuous 3D control and discrete 2D game environments. Under matched training settings, \ours{} improves the Atari100k IQM over DreamerV3 by 65.1\% and raises the human-normalized mean from 1.150 to 2.589, while increasing the mean DMC return by 31.6\%. 
We further conduct ablation studies to examine the roles of component specialization, and structured information exchange. 

In summary, our contributions are as follows:
\begin{itemize}
    \item We propose \ours{}, a neuroscience-inspired structured world model that learns both semantic and physical representations to jointly capture scene content, spatial structure, and motion.
    \item We introduce structured information flow within recurrent dynamics to coordinate complementary representations during state transitions.
    \item Extensive experiment results on the DeepMind Control Suite and Atari100k, demonstrating consistent gains over baseline method.

\end{itemize}

\section{Related Work}
\label{sec:related_work}

\paragraph{Visual World Models for Control.}
World models enable agents to predict the consequences of actions and learn behaviors from imagined experience \cite{ha2018world, Kaiser2020Model}. 
PlaNet \cite{hafner2019learning} introduced recurrent state-space models (RSSMs) for planning in latent space, while Dreamer \cite{hafner2019dream} proposed policy learning from imagined trajectories, later advanced by DreamerV2 \cite{hafner2020mastering} and DreamerV3 \cite{hafner2025mastering}.
Other world models adopt Transformer-based \cite{zhang2023storm, micheli2023transformerssampleefficientworldmodels}, diffusion-based \cite{alonso2024diffusion}, implicit \cite{hansen2024td, hansen2022temporaldifferencelearningmodel}, or token-based \cite{cohen2024improving, cohen2025simulus} dynamics, while learned dynamics also support
search-based planning~\cite{Schrittwieser_2020,ye2021masteringatarigameslimited, wang2024efficientzerov2masteringdiscrete}.
Our work builds upon RSSM-based imagination and focuses on how complementary semantic and physical information can be organized and exchanged within the recurrent dynamics.

\paragraph{Representation Learning and Future Prediction.}
Learning informative representations is essential for
predicting environment dynamics from visual observations
~\cite{gelada2019deepmdplearningcontinuouslatent,zhang2021learninginvariantrepresentationsreinforcement,schwarzer2021dataefficientreinforcementlearningselfpredictive}.
In model-free visual RL, CURL \cite{laskin2020curl} and DrQ-v2 \cite{yarats2021mastering} improve sample efficiency through contrastive learning and data augmentation.
In world models, image reconstruction provides rich supervision but may preserve visual details less relevant to control. 
Other work decouples visual representation learning from dynamics learning~\cite{seo2023maskedworldmodelsvisual}.
DreamerPro \cite{deng2022dreamerpro} replaces reconstruction with prototypical representation learning, RePo \cite{zhu2023repo} limits unnecessary observation information to improve robustness, HarmonyDream \cite{ma2023harmonydream} balances observation and reward modeling, and EAWM \cite{peng2026from} shapes representations through the prediction of automatically generated events.
DINO-WM \cite{zhou2025dinowm} predicts future pretrained visual features for zero-shot planning without pixel reconstruction.
Auxiliary prediction tasks, including depth prediction, have also long been used to enrich the representations of RL agents \cite{jaderberg2016reinforcementlearningunsupervisedauxiliary, mirowski2016learning}.
In contrast, we assign complementary semantic and physical prediction objectives to dedicated components of a structured recurrent state.
These objectives supervise the action-conditioned deterministic state before the target observation is incorporated into the posterior.

\paragraph{Structured Representations and Dynamics.}
Structured representations offer an alternative to a single undifferentiated latent state.
Graph-based physics models \cite{sanchez2018graph, battaglia2016interactionnetworkslearningobjects, kipf2018neuralrelationalinferenceinteracting, watters2017visualinteractionnetworks, sanchezgonzalez2020learningsimulatecomplexphysics}, C-SWM \cite{kipf2019contrastive}, and OP3 \cite{veerapaneni2020entity} capture object interactions and dynamics, while Slot Attention \cite{locatello2020object} learns object-centric visual representations.
Recurrent Independent Mechanisms \cite{goyal2019recurrent} divide the recurrent state into sparsely communicating modules whose specialization emerges during training. Two-stream video architectures \cite{simonyan2014two} process appearance and motion in separate pathways, echoing the ventral--dorsal distinction in human vision.
Our approach instead organizes action-conditioned recurrent dynamics around the predictive roles of semantic, geometric, and motion information.
Dedicated prediction targets encourage functional specialization; directed communication allows semantic information guide physical dynamics, while geometry and motion exchange information bidirectionally.
A free component retains information beyond these predefined roles.

\section{Method}
\label{sec:method}

\begin{figure*}
    \centering
    \includegraphics[width=0.9\linewidth]{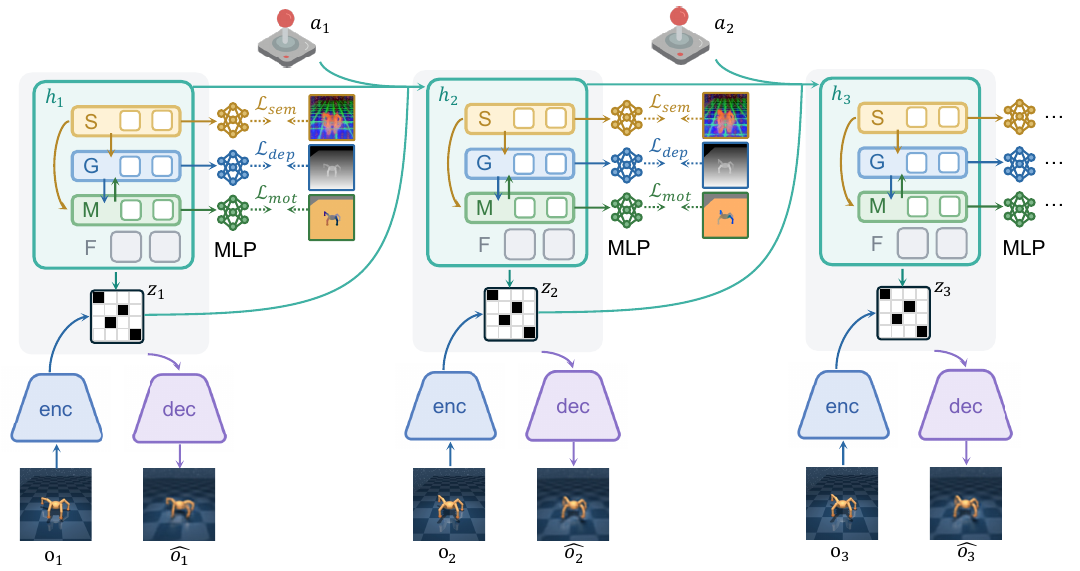}
\caption{
Overview of \ours{}.
At each time step, the observation $\mathbf{o}_t$ is encoded to infer a categorical stochastic latent $z_t$ conditioned on the recurrent state $h_t$, and the decoder reconstructs $\hat{\mathbf{o}}_t$ from $(h_t, z_t)$.
The recurrent state $h_t$ is structured into semantic (S), geometric (G), motion (M), and free (F) components, with the action $a_t$ conditioning the transition to $h_{t+1}$.
Lightweight MLP heads supervise S, G, and M with semantic, inverse-depth, and motion targets through $\mathcal{L}_{\mathrm{sem}}$, $\mathcal{L}_{\mathrm{dep}}$, and $\mathcal{L}_{\mathrm{mot}}$, respectively.
F receives no auxiliary supervision, allowing it to represent residual information.
    \label{fig:pipeline}
}
\end{figure*}
We introduce \textbf{\ours{}}, a neuroscience-inspired structured visual world model for model-based reinforcement learning. As illustrated in~\cref{fig:pipeline}, our method adopts a recurrent state-space model (RSSM) as its backbone and introduces two main designs: (1) complementary semantic and physical representations that jointly capture scene content, spatial structure, and motion; (2) structured information flow within recurrent dynamics, incorporating semantic-to-physical guidance and bidirectional geometry-motion interaction to coordinate these specialized representations during state transitions.

\subsection{Preliminaries}
\label{sec:preliminaries}
\paragraph{Recurrent State-space Model.}
We adopt a recurrent state-space model (RSSM) \cite{hafner2025mastering} to learn action-conditioned latent dynamics from RGB observations $o_t$ and actions $a_t$. The RSSM maintains a deterministic recurrent state $h_t$ and a stochastic latent state $z_t$, with state transitions defined as
\begin{equation}
\begin{aligned}
h_t &= f_\theta(h_{t-1},z_{t-1},a_{t-1}),\\
\hat z_t &\sim p_\theta(z_t\mid h_t),\\
z_t &\sim q_\theta(z_t\mid h_t,e_\theta(o_t)),
\end{aligned}
\label{eq:rssm}
\end{equation}
where $f_\theta$ is the recurrent transition function, $e_\theta$ is the observation encoder, and $p_\theta$ and $q_\theta$ denote the prior and posterior distributions, respectively. The deterministic state $h_t$ summarizes historical information without accessing the current observation $o_t$, which is incorporated through the posterior to infer $z_t$.

\paragraph{Policy Learning through Imagination.}
The learned world model enables policy learning through imagined trajectories in latent space. Starting from latent states inferred from replayed experience, the policy selects actions, and the RSSM recursively predicts subsequent states using the recurrent transition and stochastic prior, without requiring future observations. Predicted rewards provide learning signals for actor--critic optimization: the actor learns to maximize expected discounted returns along imagined trajectories, while the critic estimates the corresponding values. By generating additional training experience without new environment interactions for each imagined rollout, this process reduces reliance on direct environment sampling and supports sample-efficient policy learning.

\subsection{Recurrent State Factorization}
\label{sec:state_factorization}

We organize the deterministic recurrent state around two complementary aspects of the visual world: semantics, which describes what is present, and physics, which describes spatial structure and motion. Following this distinction, the full model decomposes the deterministic state into four components:
\begin{equation}
h_t =
\left[
h_t^S,
h_t^G,
h_t^M,
h_t^F
\right],
\label{eq:state_factorization}
\end{equation}
where $S$, $G$, $M$, and $F$ denote semantic, geometry, motion, and free components, respectively.

The semantic component $h_t^S$ is encouraged to represent high-level visual information, such as object-related features. The physical representation comprises two complementary components: $h_t^G$, which models geometric properties such as depth and spatial structure, and $h_t^M$, which models motion-related information. In addition, we introduce a free component $h_t^F$ without a dedicated auxiliary prediction target. This component retains the flexibility to represent appearance details and other information not explicitly covered by semantic or physical supervision. The components together form a unified deterministic state that remains compatible with the original RSSM and its downstream prediction objectives.

\subsection{Structured Recurrent Interaction}
\label{sec:structured_interaction}

These factorized components capture different aspects of the environment. Inspired by the interaction between functionally specialized pathways in human vision \cite{milner2017two}, we introduce structured information exchange within the recurrent transition to coordinate their updates.

\paragraph{Structured Interaction.}
We introduce a directed information-exchange mechanism motivated by the functional dependencies between semantic and physical information to coordinate complementary representations.

First, semantic information provides contextual guidance for physical modeling. For example, recognizing an object as a moving ball rather than a stationary obstacle provides useful context for predicting its behavior. We therefore allow the semantic component to inform both geometry and motion, while maintaining its own recurrent memory. Second, geometry and motion are mutually informative. Spatial structure helps interpret observed movement, whereas motion provides temporal cues about geometric relationships. We consequently enable bidirectional communication between the geometry and motion components.

Let $u_t=[z_{t-1},a_{t-1}]$ denote the input derived from the previous stochastic state and action. Each component is updated by its own recurrent transformation $\mathcal R_k$, which reads its previous state together with a component-specific memory $m_{t-1}^k$:
\begin{equation}
h_t^k =
\mathcal R_k\!\left(h_{t-1}^k,\,m_{t-1}^k,\,u_t\right),
\quad k\in\{S,G,M,F\},
\label{eq:component_update}
\end{equation}
where the component-specific memories are
\begin{equation}
\begin{aligned}
m_{t-1}^S &= h_{t-1}^S,\\
m_{t-1}^G = m_{t-1}^M
&= \left[\operatorname{sg}(h_{t-1}^S),\,h_{t-1}^G,\,h_{t-1}^M\right],\\
m_{t-1}^F
&= \left[h_{t-1}^S,\,h_{t-1}^G,\,h_{t-1}^M,\,h_{t-1}^F\right].
\end{aligned}
\label{eq:structured_interaction}
\end{equation}
Each $\mathcal R_k$ encodes $(m_{t-1}^k,u_t)$ as its input and performs a single GRU update with $h_{t-1}^k$ as the recurrent state. Thus, cross-component interaction uses previous-step states and is incorporated into the recurrent update. Here, $\operatorname{sg}(\cdot)$ denotes the stop-gradient operator. It allows the geometry and motion components to read semantic information while preventing their losses from backpropagating into the semantic component through these direct memory-read connections. This gradient restriction applies specifically to these connections and does not block indirect interactions through the shared stochastic state.

The cross-component memory reads follow the directed structure
\begin{equation}
S \rightarrow (G \leftrightarrow M).
\label{eq:information_flow}
\end{equation}
This graph specifies the direct cross-component memory reads within the deterministic recurrent transition. The free component reads from all components but is not directly read by the others.
The updated components are concatenated to form the deterministic state $h_t$ used by the stochastic prior and subsequent world-model predictions. All components are computed without accessing the target observation $o_t$. This design differs from simply attaching auxiliary prediction heads to a shared recurrent state. By introducing specialized components and directed communication within the recurrent transition, semantic and physical information can influence how the model updates its internal representation to model the evolving environment.

\begin{table*}[!t]
\centering
\caption{
Comparison on the 26-game Atari100k benchmark. Game returns are averaged over five random seeds.
Best and second-best results are in bold and underlined, respectively.
}
\label{tab:atari100k_full}
\begingroup
\footnotesize
\setlength{\tabcolsep}{8pt}
\renewcommand{\arraystretch}{0.9}
\begin{tabular}{lrrrrrrr}
\toprule
Game & DreamerV3 & REM & DIAMOND & HarmonyDream & EADream & Simulus & \textbf{\ours{}} \\
\midrule
Alien & 1024.9 & 607.2 & 744.1 & \underline{1179.3} & 776.4 & 691.8 & \textbf{1286.8} \\
Amidar & 130.8 & 95.3 & \textbf{225.8} & 166.3 & 144.2 & 104.7 & \underline{209.8} \\
Assault & 723.6 & \textbf{1764.2} & 1526.4 & 701.7 & 883.4 & \underline{1528.8} & 914.0 \\
Asterix & 1024.2 & 1637.5 & \textbf{3698.5} & 1260.2 & 1096.9 & 1477.3 & \underline{2030.9} \\
Bank Heist & \textbf{1018.9} & 19.2 & 19.7 & 627.1 & \underline{742.6} & 283.1 & 689.1 \\
Battle Zone & 11246.7 & 11826 & 4702.0 & 11563.3 & \underline{13372.0} & 10142.3 & \textbf{16994.0} \\
Boxing & 84.8 & 87.5 & 86.9 & 86.0 & 85.4 & \underline{91.2} & \textbf{99.9} \\
Breakout & 26.9 & 90.7 & 132.5 & 34.9 & 71.8 & \underline{153.4} & \textbf{202.9} \\
Chopper Command & 709.7 & 2561.2 & 1369.8 & 627.0 & 904.0 & \underline{4593.6} & \textbf{5132.6} \\
Crazy Climber & 81414.7 & 76547.6 & \textbf{99167.8} & 54687.3 & 89038.6 & 77456.3 & \underline{98533.6} \\
Demon Attack & 226.5 & \textbf{5738.6} & 288.1 & 267.0 & 152.2 & \underline{5045.9} & 400.4 \\
Freeway & 9.5 & \underline{32.3} & \textbf{33.3} & 0.0 & 0.0 & 31.2 & 7.5 \\
Frostbite & 251.7 & 240.5 & 274.1 & \textbf{1937.9} & 692.6 & 264.2 & \underline{1551.2} \\
Gopher & 4074.9 & 5452.4 & 5897.9 & \underline{9564.7} & 4415.8 & 4414.2 & \textbf{12656.5} \\
Hero & 4650.9 & 6484.8 & 5621.8 & \underline{9865.3} & 8801.8 & 6626.9 & \textbf{11141.3} \\
James Bond & 331.8 & 391.2 & 427.4 & 327.8 & 337.2 & \underline{677.3} & \textbf{757.7} \\
Kangaroo & 3851.7 & 467.6 & \underline{5382.2} & 5237.3 & 3875.6 & \textbf{7858.0} & 2655.6 \\
Krull & 7796.6 & 4017.7 & 8610.1 & 7784.0 & \underline{8729.6} & 7385.7 & \textbf{13890.4} \\
Kung Fu Master & 18917.1 & \underline{25172.2} & 18713.6 & 22131.7 & 23434.6 & 20463.1 & \textbf{30781.4} \\
Ms Pacman & 1813.3 & 962.5 & 1958.2 & \textbf{2663.3} & 1580.7 & 1331.9 & \underline{2284.8} \\
Pong & 17.1 & 18.0 & \underline{20.4} & 20.0 & 20.1 & 19.1 & \textbf{21.0} \\
Private Eye & 47.4 & 99.6 & \underline{114.3} & $-198.6$ & $-472.5$ & 58.7 & \textbf{1598.3} \\
Qbert & 873.2 & 743 & \textbf{4499.3} & 1863.3 & 1664.4 & 2234.0 & \underline{4239.3} \\
Road Runner & 14478.3 & 14060.2 & 20673.2 & 12478.3 & 12518.6 & \textbf{26325.0} & \underline{21749.8} \\
Seaquest & 479.1 & \underline{1036.7} & 551.2 & 540.7 & 557.9 & \textbf{1602.7} & 813.9 \\
Up N Down & 20183.2 & 3757.6 & 3856.3 & 10007.1 & \underline{28408.2} & 3609.9 & \textbf{188609.3} \\
\midrule
HNS Mean ($\uparrow$) & 1.150 & 1.222 & 1.459 & 1.200 & 1.290 & \underline{1.609} & \textbf{2.589} \\
HNS Median ($\uparrow$) & 0.575 & 0.280 & 0.373 & 0.634 & 0.651 & \underline{0.737} & \textbf{0.765} \\
IQM ($\uparrow$) & 0.521 & 0.673 & 0.641 & 0.561 & 0.593 & \textbf{0.913} & \underline{0.860} \\
Optimality Gap ($\downarrow$) & 0.501 & 0.482 & 0.480 & 0.473 & 0.474 & \underline{0.424} & \textbf{0.411} \\
\bottomrule
\end{tabular}
\endgroup
\end{table*}
\subsection{Predictive Supervision and Training}
\label{sec:predictive_supervision}

To encourage the structured components to learn their intended roles, we introduce auxiliary objectives for predicting the semantic and physical properties of the upcoming observation. The supervision targets are obtained from pretrained vision models or available simulator information.

\paragraph{Pre-observation Prediction.}
A central design choice is to supervise the deterministic components before the target observation is incorporated into the RSSM posterior. Specifically, we predict
\begin{equation}
\begin{aligned}
\hat y_t^S &= g_S(h_t^S),\\
\hat y_t^G &= g_G(h_t^G),\\
\hat y_t^M &= g_M(h_t^M),
\end{aligned}
\label{eq:predictions}
\end{equation}
where $g_S$, $g_G$, $g_M$ are component-specific prediction heads. Since $h_t$ is computed from $(h_{t-1},z_{t-1},a_{t-1})$, these predictions do not condition on the target observation $o_t$ or its posterior stochastic state. The model must therefore predict the corresponding properties using historical information and the executed action, rather than extracting them from the observation being predicted.
This aligns auxiliary supervision with the information available during imagined rollouts, where future observations are unavailable.

\paragraph{Semantic Supervision.}
We use a frozen DINOv2 encoder \cite{oquab2023dinov2} to provide semantic supervision. For each training observation, we extract spatial patch features and reduce their dimensionality through principal component analysis (PCA):
\begin{equation}
y_t^S =
\mathcal N_S\left(
\operatorname{PCA}_{K}
\left(
\operatorname{DINOv2}(\bar o_t)
\right)
\right),
\label{eq:semantic_target}
\end{equation}
where $\bar o_t$ denotes the training-time teacher image, $K$ is the retained feature dimension, and $\mathcal N_S$ denotes target normalization.
These features provide dense visual representations that capture semantic and appearance-related information.

\paragraph{Physical Supervision.}
We supervise the physical representation through complementary geometry and motion targets.
For geometry, we use inverse depth to characterize the spatial structure of the scene:
\begin{equation}
y_t^G =
\mathcal N_G\left(
\operatorname{Pool}(D_t^{-1})
\right),
\label{eq:geometry_target}
\end{equation}
where $D_t$ denotes the depth associated with the target observation, and $\operatorname{Pool}$ aggregates the target onto a spatial grid. 
In our main DMC experiments, $D_t$ is obtained directly from the simulator.

For motion, we supervise the model using displacement between consecutive time steps:
\begin{equation}
y_t^M =
\mathcal N_M\left(
\operatorname{Pool}
(\Delta_{t-1\rightarrow t})
\right),
\label{eq:motion_target}
\end{equation}
where $\Delta_{t-1\rightarrow t}$ denotes the corresponding motion field. Depending on the environment, we use either two-dimensional optical flow estimated by a pretrained RAFT model \cite{teed2020raft} or camera-relative scene flow derived from simulator information. The latter represents three-dimensional scene-point displacement in camera coordinates and includes the effect of camera motion. Geometry describes the scene's spatial configuration, while motion provides information about its temporal evolution. By supervising these properties through separate but interacting recurrent components, we encourage the model to learn complementary physical representations.

\paragraph{Joint Optimization.}
We jointly optimize the original world-model objectives and the auxiliary semantic and physical objectives.
Let $\mathcal K$ denote the set of available supervision targets.
The auxiliary objective is
\begin{equation}
\mathcal L_{\mathrm{SP}} =
\sum_{k\in\mathcal K}
\lambda_k\mathcal L_k,
\label{eq:auxiliary_objective}
\end{equation}
where $\lambda_k$ controls the contribution of each target loss and
\begin{equation}
\mathcal L_k =
\mathbb E\left[
v_t\,\tilde{\mathcal L}_{k,t}
\right],
\label{eq:component_loss}
\end{equation}
with $v_t$ equal to zero at episode starts and one otherwise.
The per-step loss $\tilde{\mathcal L}_{k,t}$ uses squared $\ell_2$ errors averaged over target channels.
Semantic and inverse-depth errors are summed over all spatial locations, while motion errors are averaged using spatial validity weights and multiplied by the number of locations.
Exact loss normalization, target preprocessing, and loss weights are detailed in the appendix.
The complete world-model objective is
\begin{equation}
\boxed{
\begin{aligned}
\mathcal L_{\mathrm{WM}}
={}&
\mathcal L_{\mathrm{rec}}
+\mathcal L_{\mathrm{rew}}
+\mathcal L_{\mathrm{cont}}\\
&+\beta_{\mathrm{dyn}}\mathcal L_{\mathrm{dyn}}
+\beta_{\mathrm{rep}}\mathcal L_{\mathrm{rep}}
+\mathcal L_{\mathrm{SP}},
\end{aligned}
}
\label{eq:full_objective}
\end{equation}
where the observation reconstruction, reward prediction, and continuation prediction losses are
\begin{equation}
\begin{aligned}
\mathcal L_{\mathrm{rec}}
&= -\mathbb E\left[\log p_\theta(o_t\mid h_t,z_t)\right],\\
\mathcal L_{\mathrm{rew}}
&= -\mathbb E\left[\log p_\theta(r_t\mid h_t,z_t)\right],\\
\mathcal L_{\mathrm{cont}}
&= -\mathbb E\left[\log p_\theta(c_t\mid h_t,z_t)\right],
\end{aligned}
\label{eq:prediction_losses}
\end{equation}
with $c_t$ denoting the episode continuation indicator.
For brevity, let $q_t=q_\theta(z_t\mid h_t,e_\theta(o_t))$
and $p_t=p_\theta(z_t\mid h_t)$ denote the posterior and prior distributions.
Following prior works~\cite{hafner2025mastering,peng2026from},
the dynamics and representation losses are
\begin{equation}
\begin{aligned}
\mathcal L_{\mathrm{dyn}}
&=\mathbb E\left[
\max\left(1,
D_{\mathrm{KL}}\left(
\operatorname{sg}[q_t]\;\|\;p_t
\right)\right)
\right],\\
\mathcal L_{\mathrm{rep}}
&=\mathbb E\left[
\max\left(1,
D_{\mathrm{KL}}\left(
q_t\;\|\;\operatorname{sg}[p_t]
\right)\right)
\right],
\end{aligned}
\label{eq:latent_losses}
\end{equation}
where $\operatorname{sg}[\cdot]$ denotes the stop-gradient operator,
and the lower bound of $1$ implements free-bits regularization.
Expectations are taken over replayed experience and posterior latent samples.
The coefficients $\beta_{\mathrm{dyn}}$ and $\beta_{\mathrm{rep}}$
follow the baseline training settings.

\section{Experiments}
\label{sec:experiments}
\subsection{Experimental Setup}
\label{sec:experimental_setup}
\paragraph{Benchmarks and training budgets.}
We evaluate on Atari100k~\cite{Kaiser2020Model} (26 discrete-control games, 100K agent interactions, i.e., 400K frames with action repeat four) and ten image-based DeepMind Control
Suite (DMC) tasks~\cite{tassa2018deepmind} (500K agent interactions, action repeat two).
The DMC tasks cover balancing, locomotion, and manipulation.
\paragraph{Baselines and evaluation.}
We compare against DreamerV3~\cite{hafner2025mastering},
REM~\cite{cohen2024improving}, DIAMOND~\cite{alonso2024diffusion},
HarmonyDream~\cite{ma2023harmonydream}, EADream~\cite{peng2026from},
and Simulus~\cite{cohen2025simulus} on Atari100k, and
CURL~\cite{laskin2020curl}, DrQ-v2~\cite{yarats2021mastering},
TD-MPC2~\cite{hansen2024td}, DreamerV3, and EADream on DMC. 
Our agent takes RGB observations as input and operates in each environment's standard action space. 
Auxiliary supervision is used only during training, and no additional sensors or teacher models are required at inference. 
All the results are averaged over 5 random seeds.
Each trained Atari agent is evaluated over 100 episodes, and each DMC agent over ten episodes.
Atari returns are also summarized by human-normalized mean, median, interquartile mean (IQM), and optimality gap. More detail are presented in Appendix~\ref{sec:app_setup}.
\begin{table*}[!t]
\centering
\caption{
Comparison on ten challenging DMC tasks under 500K agent interactions (1M environment steps).
Our results are averaged over five independent random seeds. Baseline results are taken from prior work.
}
\label{tab:dmc_500k}
\begingroup
\footnotesize
\setlength{\tabcolsep}{8pt}
\renewcommand{\arraystretch}{0.9}
\begin{tabular}{lcccccc}
\toprule
Task & CURL & DrQ-v2 & TD-MPC2 & DreamerV3 & EADream & \textbf{\ours{}} \\
\midrule
Acrobot Swingup
 & 5.1 & 128.4 & 241.3 & 210.0 & \textbf{452.1} & \underline{428.7} \\
Cartpole Swingup Sparse
 & 236.2 & 706.9 & 790.0 & \underline{792.9} & \textbf{825.8} & 772.9 \\
Cheetah Run
 & 474.3 & 691.0 & 537.3 & 728.7 & \underline{874.3} & \textbf{911.1} \\
Finger Turn Easy
 & 338.0 & 448.4 & 820.8 & 787.7 & \underline{916.6} & \textbf{986.3} \\
Finger Turn Hard
 & 215.6 & 220.0 & 865.6 & 810.8 & \underline{921.5} & \textbf{982.0} \\
Hopper Hop
 & 152.5 & 189.9 & 267.6 & \underline{369.6} & 311.5 & \textbf{403.2} \\
Hopper Stand
 & 786.8 & 893.0 & 790.3 & 900.6 & \underline{926.2} & \textbf{958.4} \\
Quadruped Run
 & 141.5 & 407.0 & 283.1 & 352.3 & \underline{648.7} & \textbf{828.4} \\
Quadruped Walk
 & 123.7 & \underline{660.3} & 323.5 & 352.6 & 580.3 & \textbf{964.8} \\
Walker Run
 & 376.2 & 517.1 & 671.9 & \underline{757.8} & \textbf{784.8} & 743.5 \\
\midrule
Mean ($\uparrow$)
 & 285.0 & 486.2 & 559.2 & 606.3 & \underline{723.8} & \textbf{797.9} \\
Median ($\uparrow$)
 & 225.9 & 482.8 & 604.6 & 743.3 & \underline{805.3} & \textbf{869.8} \\
\bottomrule
\end{tabular}
\endgroup

\end{table*}
\paragraph{Adaptation Across Environments.}
For 3D DMC environments, we allocate recurrent capacity to $(S,G,M,F)$ in a $2{:}2{:}2{:}2$ ratio, with $\mathcal K=\{S,G,M\}$. The semantic, geometry, and motion targets are DINOv2 features, inverse depth, and scene flow, respectively. For 2D Atari environments, depth supervision is unavailable, so geometry capacity is reassigned to $F$, yielding a $2{:}2{:}4$ allocation across $(S,M,F)$. We use $\mathcal K=\{S,M\}$ with DINOv2 features and 2D optical flow as targets. The interaction in Eq.~\ref{eq:structured_interaction} reduces to $S\rightarrow M$, with $F$ reading from both $S$ and $M$.

\subsection{Quantitative Results}
\label{sec:main_results}
\paragraph{Atari100k.}
Table~\ref{tab:atari100k_full} reports returns on all 26 games.
\ours{} exceeds DreamerV3 on \textbf{23/26} games and achieves the highest mean return on \textbf{13} games among the compared methods.
In head-to-head comparisons, it outperforms every baseline on at least 19 of the 26 games (Appendix~\ref{sec:app_pairwise}).
The human-normalized mean reaches 2.589, exceeding the strongest baseline, Simulus (1.609), by 60.9\%.
Beyond the mean, \ours{} achieves the highest median HNS of 0.765 and the lowest optimality gap of 0.411, compared with 0.737 and 0.424 for Simulus, respectively.
Its IQM of 0.860 ranks second to Simulus (0.913), while exceeding REM (0.673), DIAMOND (0.641), and EADream (0.593).
At the game level, \ours{} improves over Simulus on Breakout by 32.3\% and HarmonyDream on Gopher by 32.3\%, both of which are the strongest competing methods on the respective games.
On Up N Down, it achieves 188,609.3, approximately 6.64 times the return of the strongest baseline, EADream (28,408.2).

\paragraph{DMC.}
On ten DMC tasks, Table~\ref{tab:dmc_500k} shows that \ours{}
reaches a mean return of \textbf{797.9}, improving over DreamerV3
(606.3) by \textbf{31.6\%} and EADream (723.8) by \textbf{10.2\%}.
The median reaches \textbf{869.8}, and \ours{} attains the highest reported value on seven of the ten tasks. Particularly strong improvements over DreamerV3 arise on Quadruped Walk (964.8 vs. 352.6), Quadruped Run (828.4 vs. 352.3), Finger Turn Easy (986.3 vs. 787.7), and Finger Turn Hard (982.0 vs. 810.8).
Together, these benchmarks indicate that the benefits extend from 2D games to 3D continuous control.

\subsection{Qualitative Results}
\label{sec:qualitative_comparison}
\begin{figure}[h]
    \centering
    \includegraphics[width=1\linewidth]{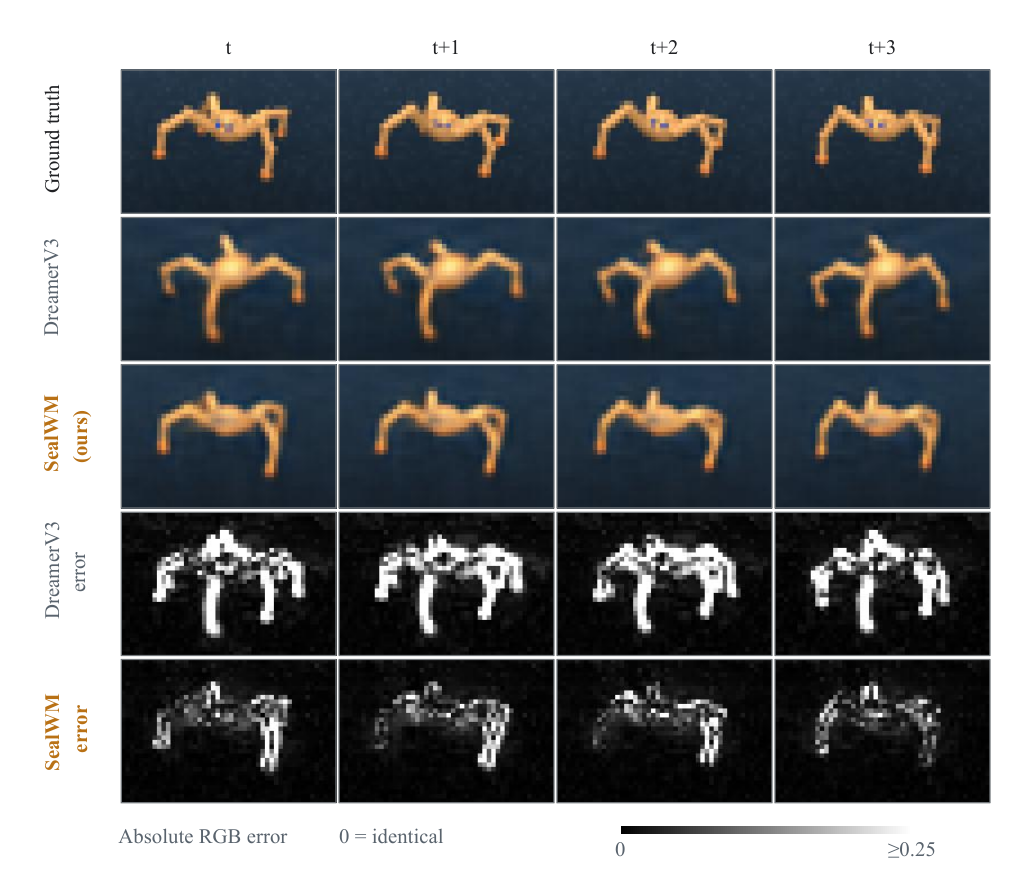}
    \caption{Qualitative comparison of imagined rollouts. The top three rows show ground-truth observations, DreamerV3 predictions, and \ours{} predictions, respectively.
The bottom two rows show the corresponding absolute RGB error maps for DreamerV3 and \ours{}, with brighter pixels indicating larger errors.}
    \label{fig:rollout}
\end{figure}

We qualitatively compare the imagined rollouts of \ours{} and DreamerV3 by decoding their predicted latent states into RGB frames. \cref{fig:rollout} presents the predictions alongside ground-truth observations and absolute RGB error maps. In the illustrated quadruped sequence, \ours{} more closely preserves the robot's body configuration and limb positions across the displayed prediction steps. DreamerV3 exhibits larger pose discrepancies, with pronounced errors around the torso and legs. The error maps for \ours{} show smaller discrepancies over the body, although residual errors remain around the limbs and object boundaries. These examples provide qualitative evidence of improved spatial fidelity in the imagined rollouts, complementing the quantitative control results.

\begin{figure*}[htbp]
    \centering
    \includegraphics[width=1\linewidth]{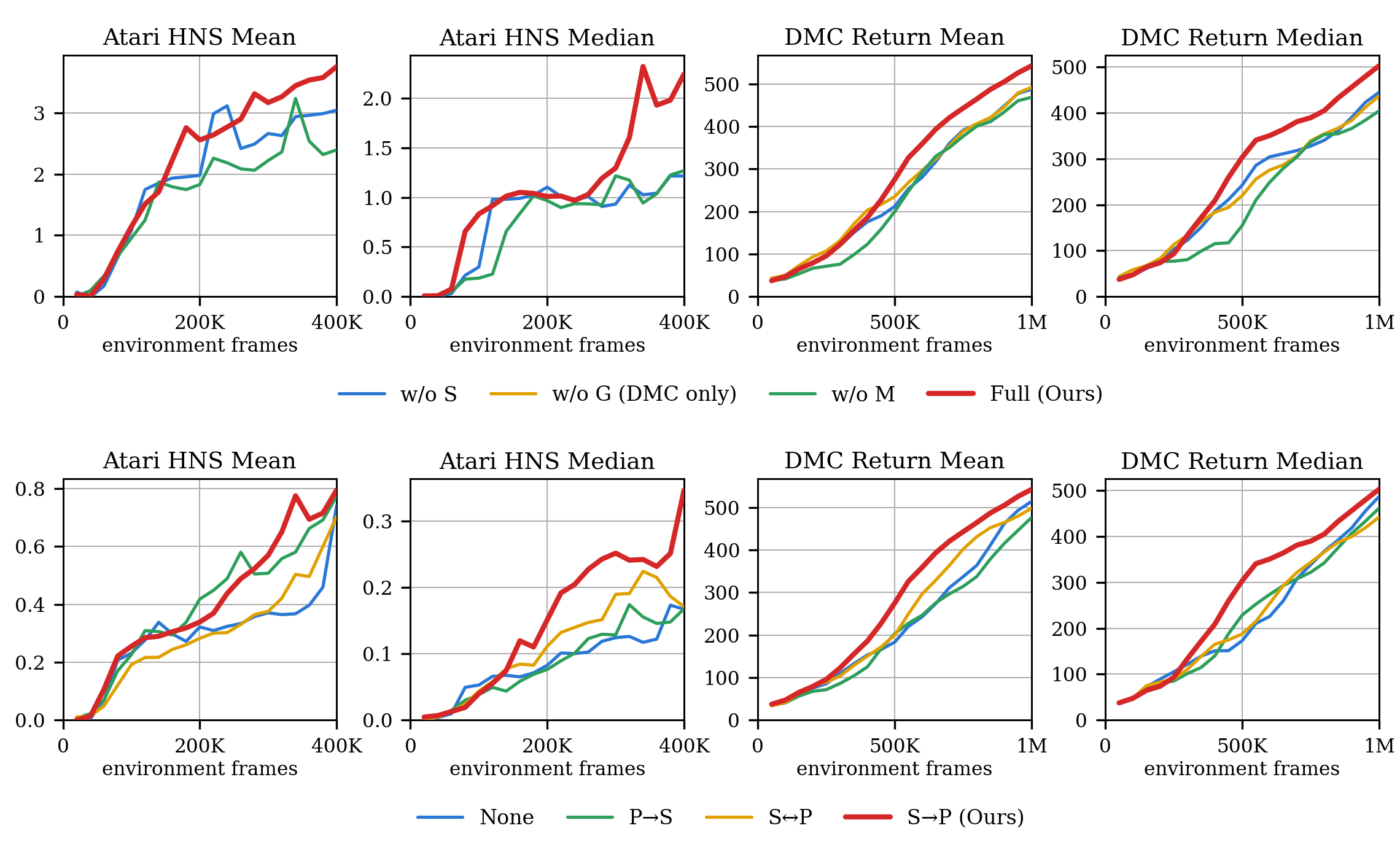}
    \caption{Ablation studies of specialized components and communication topology.
    The top row compares the full model with variants removing semantic (S), geometry (G), or motion (M) components.
    The bottom row compares communication directions, where $P$ denotes motion in Atari and geometry--motion in DMC}
    \label{fig:ablation}
\end{figure*}

\subsection{Ablation Studies}
\label{sec:ablation_studies}

We examine the contributions of specialized recurrent components and structured communication through ablation studies.
Figure~\ref{fig:ablation} reports mean and median training scores across selected task subsets, using human-normalized returns for Atari and raw episode returns for DMC.

\paragraph{Specialized recurrent components.}
The top row of Fig.~\ref{fig:ablation} compares SealWM with variants that remove individual components on nine Atari games and four DMC tasks.
On Atari, SealWM reaches a mean HNS of 3.76 at 400K frames, compared with 3.05 without semantics and 2.40 without motion.
Its median HNS reaches 2.25, exceeding 1.22 and 1.27 for the respective variants.
On DMC, removing any component reduces the final mean and median returns.
SealWM achieves a mean return of 542.8 and a median of 503.1, compared with the strongest ablated results of 492.1 and 445.1, respectively.
These comparisons support the complementary roles of the specialized components.

\paragraph{Directed recurrent communication.}
The bottom row of Fig.~\ref{fig:ablation} compares communication topologies on five Atari games and four DMC tasks, retaining the component-specific prediction targets.
Here, $P$ denotes motion in Atari and the geometry--motion representation in DMC.
On Atari, semantic-to-physical guidance ($S\rightarrow P$) achieves a final mean HNS of 0.795, compared with 0.741 without communication, 0.773 under reversed guidance ($P\rightarrow S$), and 0.703 with bidirectional exchange ($S\leftrightarrow P$).
The separation is larger in median HNS, which reaches 0.346 versus 0.167--0.171 for the alternatives.
On DMC, the proposed direction achieves a final mean return of 542.8 and a median of 503.1, exceeding 514.6 and 486.9 for the strongest alternative, no communication.
These results favor semantic-to-physical direct recurrent communication among the evaluated topologies and indicate that adding reverse memory-read connections does not necessarily improve learning.

\FloatBarrier

\section{Conclusion}
\label{sec:conclusion}

We presented \ours{}, a structured world model that organizes recurrent states into specialized semantic and physical components. Directed recurrent memory reads coordinate these components, while training-only auxiliary supervision encourages specialization. Experiments on Atari100k and the DeepMind Control Suite demonstrate improvements over DreamerV3, with ablations supporting the benefits of complementary representations and structured recurrent communication.

{
    \small
    \bibliographystyle{ieeenat_fullname}
    \bibliography{main}
}
\newpage

\end{document}